\documentclass[pdflatex,sn-mathphys-num]{sn-jnl}
\usepackage[utf8]{inputenc}
\usepackage[T1]{fontenc}
\usepackage{amsmath,amssymb,amsfonts}
\usepackage{graphicx}
\usepackage{algorithm}
\usepackage{algorithmic}
\usepackage{enumitem}
\usepackage{balance} 
\usepackage{textcomp}
\usepackage{xcolor}
\usepackage{lipsum}
\usepackage{booktabs}
\usepackage{subcaption}
\usepackage{mwe}
\usepackage{adjustbox}
\usepackage{breqn}
\usepackage{fancyhdr}
\usepackage{multirow}
\usepackage{csquotes}
\usepackage{colortbl}
\usepackage{comment}
\usepackage{hyperref}
\newcommand{\cmark}{\ensuremath{\checkmark}}
\newcommand{\xmark}{\ensuremath{\times}}
\begin{document}

\title[Federated Learning with Locally Learned Spiking Neural Networks]{Federated Learning with Locally Learned Spiking Neural Networks}

\author[1]{\fnm{Mohammadnavid} \sur{Ghader}}\email{m\_ghader@sbu.ac.ir}

\author*[1]{\fnm{Saeed Reza} \sur{Kheradpisheh}}\email{s\_kheradpisheh@sbu.ac.ir}

\author[2]{\fnm{Bahar} \sur{Farahani}}\email{b\_farahani@sbu.ac.ir}

\author[3]{\fnm{Mahmood} \sur{Fazlali}}\email{m.fazlali@herts.ac.uk}

\affil*[1]{\orgdiv{Department of Computer and Data Science, Faculty of Mathematical Sciences}, \orgname{Shahid Beheshti University}, \city{Tehran}, \country{Iran}}

\affil[2]{\orgdiv{Cyberspace Research Institute}, \orgname{Shahid Beheshti University}, \city{Tehran}, \country{Iran}}

\affil[3]{\orgdiv{Cybersecurity and Computing Systems Research Group}, \orgname{University of Hertfordshire}, \city{Hatfield}, \country{United Kingdom}}

\abstract{Federated learning (FL) enables collaborative model training across distributed clients while keeping local data decentralized, making it attractive for privacy-sensitive and resource-constrained applications. However, conventional FL approaches predominantly rely on backpropagation-based artificial neural networks, which can impose substantial computational requirements on edge devices. Spiking Neural Networks (SNNs) offer an energy-efficient alternative by processing information through sparse, event-driven neuronal activity. However, the use of non-backpropagation-based SNN learning algorithms does not typically result in models with high accuracy. On the other hand, employing SNNs trained using global backpropagation algorithms can incur substantial computational and operational costs.
This paper presents a federated learning framework with layer-wise locally learned spiking neural networks, in which client-side model training is performed using local learning mechanisms without requiring conventional end-to-end backpropagation. Each participating client independently updates its local SNN using information available at the corresponding layers or neurons and periodically communicates the resulting model parameters or updates to a central server for aggregation. This approach combines the decentralized learning paradigm of FL with the event-driven and potentially energy-efficient computation of SNNs, while reducing the dependence on global gradient propagation. The proposed framework is evaluated on spiking benchmark datasets and the experimental results demonstrate the effectiveness of integrating local-learning-based SNNs into federated learning frameworks and underscore their potential for enabling computationally efficient decentralized learning on resource-constrained edge devices.}


\keywords{Federated Learning, Spiking Neural Network, Local Learning}

\maketitle

\section{Introduction}

Federated learning has emerged as a promising paradigm for collaboratively training deep learning models across distributed devices while keeping raw data localized, thereby reducing the need for centralized data collection and improving data privacy~\cite{fl, Li2024}. However, deploying conventional ANNs in federated environments remains challenging due to the computational and communication constraints of resource-limited edge devices~\cite{Yang2022Lead, HFedSNN}. These challenges become particularly pronounced as the number of participating clients increases, the amount of data available to individual clients decreases, and the underlying data distributions become increasingly heterogeneous~\cite{Venkatesha2021, ijcai2025p767}. In this context, SNNs have attracted increasing attention as an alternative architecture for federated deep learning because their event-driven computation, temporal information processing, and sparse neuronal activity provide several properties that are well aligned with the requirements of distributed and resource-constrained learning.

Spiking neural networks may enhance the scalability and generalization of federated learning by exploiting temporal neuronal dynamics. Unlike conventional artificial neural networks~\cite{Venkatesha2021}, whose local models may overfit when client-level data are limited, SNNs leverage temporal information and neuronal state evolution to promote distributed representations and provide implicit temporal regularization during gradient-based optimization~\cite{Kaimal2026}. Also, SNNs offer computational and energy-efficiency advantages for federated edge intelligence by exploiting event-driven, sparse spike processing. Unlike conventional ANNs, which predominantly rely on dense multiply-and-accumulate (MAC) operations, SNNs can leverage less expensive accumulate operations to reduce computational overhead and energy consumption~\cite{Venkatesha2021, HFedSNN}.
In addition to computational efficiency, the event-driven nature of SNNs can contribute to reducing the communication burden associated with federated optimization. Communication between clients and the aggregation server is one of the principal bottlenecks in FL because conventional approaches generally exchange dense, continuous-valued model parameters or parameter updates. SNNs naturally generate sparse spatial and temporal activity patterns, which create opportunities to transmit compressed representations rather than dense numerical information, with techniques such as spike-based knowledge distillation~\cite{Liu2022}. 
Another major challenge is that statistical heterogeneity in FL causes client drift and unstable convergence due to Non-IID data distributions~\cite{Non-IID}. SNNs may mitigate this challenge through temporal information processing and threshold-based spike generation~\cite{Venkatesha2021}. Neuronal firing thresholds suppress weak, sub-threshold responses, filtering potentially irrelevant information.
Also, conventional FL remains vulnerable to privacy attacks that reconstruct sensitive training data from shared gradients. SNNs offer potential privacy benefits through discrete and sparse spike representations. When communication relies on spikes or distilled spiking outputs, less continuous gradient information may be exposed, potentially reducing opportunities for information leakage~\cite{snnprivacy}.

Although the existing BP-based SNN models in federated learning settings offer several advantages, the use of backpropagation introduces certain limitations. This paradigm requires storing membrane potentials, synaptic currents, and spike traces over multiple time steps and propagating a global error signal backward through the entire network. As a result, it suffers from high memory consumption, sequential and computationally expensive training, sensitivity to approximate gradients, and limited biological plausibility because of its reliance on symmetric forward and feedback pathways~\cite{kaiser2020decolle,benchmark2024locality}. These limitations become more pronounced in federated learning, where heterogeneous and resource-constrained edge clients must perform multiple local training iterations and transmit model updates under tight computation, memory, energy, and communication budgets~\cite{Venkatesha2021}. Prior FL-SNN approaches have largely adopted conventional global backpropagation on client devices, thereby inheriting these inefficiencies and restricting their suitability for neuromorphic and edge deployments. To address this gap, we propose a layer-wise local SNN training algorithm for federated learning. Instead of computing a single global objective and propagating errors across all layers, our method assigns a local training objective to each layer, allowing parameters to be updated using only locally available information. This locality-aware formulation reduces the need for full-network error propagation and lowers the computational footprint of client-side training, while its modular updates are naturally compatible with federated aggregation. 

Inspired by the advantages of layer-wise local learning mechanisms for training spiking neural networks, particularly their compatibility with federated learning paradigms, this study introduces a forward-only SNN learning framework. The key contributions of this work are summarized as follows:

\begin{itemize}
    \item We propose a federated learning orchestration in which clients use convolutional backpropagation-free spiking neural network models in training.
    
    \item A training approach for spiking neural networks employs local layer-wise learning, leveraging computational efficiency, black-box handling, and additional advantages.

    \item Experimental evaluations on spiking datasets, including SHD and DVS-Gesture, show that the proposed SNN model trained with the layer-wise local learning algorithm achieves competitive accuracy relative to conventional backpropagation-based models for federated learning scenarios.
   
\end{itemize}

The remainder of this paper is organized as follows. Section~\ref{sec2} reviews related work on federated learning with spiking neural networks and backpropagation-free SNN training algorithms. Section~\ref{sec3} presents the proposed method, while Section~\ref{sec4} describes the experimental setup and discusses the results. Finally, Section~\ref{sec5} concludes the paper and outlines potential directions for future research. All implementation code is publicly available on GitHub.\footnote{\url{https://github.com/mngh-cs/FOSNN_FL}}


\section{Related Work}
\label{sec2}
This section reviews existing research on spiking neural networks in federated learning environments and layer-wise local learning approaches. First, we discuss recent advances in federated SNNs, focusing on decentralized training strategies and their applicability to resource-constrained edge devices. Subsequently, we review backpropagation-free and layer-wise local learning methods for SNNs, highlighting their underlying learning mechanisms and architectural developments.

\subsection{Federated Learning with SNNs}

The integration of spiking neural networks with federated learning has emerged as a promising research direction for enabling privacy-preserving and energy-efficient learning on distributed edge devices. Early studies in this area mainly focused on demonstrating the feasibility of combining event-driven neural computation with decentralized optimization, in which multiple distributed nodes collaboratively optimize a global SNN model without sharing their local data. Skatchkovsky et al.~\cite{Skatchkovsky2020} investigated distributed learning mechanisms for spiking neural networks in a federated setting and presented one of the initial efforts toward federated SNN learning. Their work explored applying local learning rules in decentralized environments, where individual devices independently update their SNN parameters and exchange model information rather than raw data. This approach demonstrated SNNs' potential as suitable candidates for edge-based federated systems because of their sparse, event-driven computation and reduced communication requirements. Venkatesha \textit{et al.}~\cite{Venkatesha2021} investigated applying surrogate-gradient-based training methods in a federated environment, enabling SNN models to be optimized using gradient-based approaches while maintaining the decentralized nature of FL. The authors demonstrated that SNNs can achieve competitive performance in federated scenarios using conventional aggregation mechanisms such as FedAvg~\cite{fedavg}. In another related direction, Yang \textit{et al.}~\cite{Yang2022Lead} introduced the Leader-Follower Neuromorphic Learning (LFNL) framework, which explored decentralized SNN training using an approximate backpropagation strategy. Unlike conventional federated learning architectures that rely on a centralized server for global model aggregation, LFNL mitigates the vulnerability of a single aggregation point by dynamically selecting a resource-rich edge node as the leader to coordinate parameter aggregation among distributed follower nodes. In this framework, each participating device updates its local SNN parameters through a pseudo-differentiable gradient approximation mechanism.
In another application-oriented study, Xie \textit{et al.}~\cite{Xie2022} investigated efficient federated learning with spiking neural networks for traffic sign recognition in an Internet of Vehicles scenario. Their work developed a federated SNN framework that enables collaborative training among distributed vehicles while preserving local data privacy. The proposed approach employed spike-based neural processing and evaluated the capability of SNN models to perform recognition tasks in a federated environment.


Although previous studies demonstrated the feasibility of federated learning for spiking neural networks, practical deployment on edge devices introduces additional challenges due to differences in computational resources, memory capacity, and communication conditions among participating clients. Tumpa \textit{et al.}~\cite{Tumpa2023} further investigated federated SNN learning under heterogeneous hardware constraints by considering the diversity of memory and computation capabilities among edge clients. The authors proposed a heterogeneous federated SNN framework that enables devices with different resource availability to participate in collaborative training. Their approach employed activation checkpointing and time-skipping techniques to reduce the memory requirements associated with temporally unrolled SNN training. By allowing memory-rich, memory-limited, and memory-deficient clients to train appropriate versions of the SNN model, the framework increased the accessibility of federated SNN training for resource-constrained devices. Karilanova \textit{et al.}~\cite{Karilanova2026} investigated temporal heterogeneity in federated SNN learning, where edge devices operate at different temporal resolutions on spiking data due to hardware and energy constraints. They proposed the federated learning with Temporal Resolution Adaptation (FedTA) framework, which integrates temporal adaptation mechanisms into the federated aggregation process. FedTA enables clients to train SNN models using their local temporal resolutions while maintaining compatibility with the global model by adapting neuron dynamics before aggregation and model distribution.

Beyond the development of general federated SNN learning frameworks, some studies have explored their application in practical edge intelligence scenarios, leveraging the decentralized learning capability, privacy preservation, and energy efficiency of neuromorphic computation. Zanganeh \textit{et al.}~\cite{Zanganeh2026} proposed SpikeFed, a federated training framework for spiking neural networks applied to event-based vision tasks. The proposed framework investigated the integration of federated learning with event-driven vision data, where local SNN models were trained on distributed clients and aggregated using a federated optimization strategy. The study analyzed the influence of federated training configurations, including the number of participating clients and local training settings, on the convergence behavior of event-based vision models. Beyond event-based vision, Kaimal \textit{et al.}~\cite{Kaimal2026} investigated federated SNN learning for audio processing on resource-constrained edge hardware, in addition to visual and sensing applications. Their work explored the deployment of spiking neural models for distributed audio intelligence, emphasizing the importance of low-power computation and efficient processing on embedded platforms.

\subsection{Layer-wise local learning in SNNs}

To mitigate some of thses challenges in BP-based SNN training, several layer-wise local learning algorithms have been proposed. These algorithms are inspired by some concepts of the forward-forward algorithm (FF)~\cite{Hinton2022TheFA} such as negative samples, goodness calculation, and etc.

An early attempt in this direction was presented by Ororbia~\cite{Ororbia2023CSDP}, who introduced Contrastive Signal-Dependent Plasticity (CSDP), an event-driven generalization of the forward-forward learning paradigm for recurrent SNNs. In this framework, individual neuronal layers operate in parallel and adapt their synaptic weights using locally available information without requiring global error propagation or dedicated error-feedback pathways. Specifically, CSDP incorporates an activation trace to smooth sparse spike activities and employs a local contrastive objective to increase the goodness of in-distribution (positive) samples while suppressing the responses to out-of-distribution (negative) samples. Synaptic modifications are performed through a modulated Hebbian-like learning rule that utilizes local pre- and postsynaptic spike activities.

Subsequently, Terres-Escudero et al.~\cite{TerresEscudero2024Robustness} proposed a spiking adaptation of the forward-forward algorithm for fully spiking neural networks based on LIF neurons~\cite{LIF}. To accommodate the discrete and temporally bounded nature of spike-based representations, they introduced two alternative goodness functions such as an unbounded formulation based on the aggregation of spike counts across time and a bounded formulation based on the average neuronal firing activity. These functions enable each layer to independently optimize its representations through contrastive learning using positive and negative samples, with surrogate gradients employed for local parameter optimization. Furthermore, they introduced the FF-SCP algorithm, which exploits the class-specific geometric structure of the learned latent space to improve out-of-distribution detection. Unlike conventional centroid-based approaches, FF-SCP measures the minimum distance between sample representations and class-specific latent manifolds.

More recently, Ghader et al.~\cite{Ghader2026BackpropagationFree} introduced a backpropagation-free SNN training framework directly inspired by the Forward-Forward algorithm. Their approach employs two forward passes involving positive and negative samples, which are generated by embedding correct and incorrect class labels into the input representations, respectively. To improve the effectiveness of contrastive learning, they further proposed a hard-negative sampling strategy that selects challenging incorrect labels based on the goodness scores of candidate classes. The goodness of each layer is evaluated using the squared spike counts of its neurons, and a layer-specific contrastive loss is subsequently employed to update its synaptic weights independently using surrogate gradients. Consequently, the learning process eliminates the need for global error propagation across network layers.

To further extend Forward-Forward-based learning toward convolutional architectures, Xu et al.~\cite{FFGAF} proposed the FFGAF-SNN framework, which enables the training of convolutional spiking neural networks without relying on surrogate gradients. Their approach exploits the Forward-Forward algorithm's ability to incorporate black-box components by treating integrate-and-fire (IF) neuronal activation layers as non-trainable encoding modules, thereby eliminating the need to differentiate through non-differentiable spike-activation functions. The proposed architecture combines trainable convolutional blocks with intermediate spiking-neuron layers, with the convolutional components optimized using FF-based learning objectives. To reduce information loss during spike encoding, the authors introduced a modified ReLU activation function and output normalization, thereby improving the transmission of feature representations across spiking layers. Furthermore, they developed a class-aware channel allocation mechanism based on inter-class feature similarities, which dynamically distributes network resources according to the discriminative complexity of different classes.


Table~\ref{tab:related_work} presents a comparative overview of the aforementioned studies with respect to their network architectures, learning paradigms, and support for federated learning. As the table shows, although most existing federated SNN approaches employ surrogate-gradient-based learning and account for edge constraints, they predominantly rely on conventional global backpropagation. In particular, the adoption of layer-wise local learning mechanisms, which can eliminate the need for global error backpropagation, remains largely unexplored within federated SNN frameworks. This limitation motivates the development of a federated learning framework based on convolutional spiking neural networks trained using backpropagation-free, layer-wise local learning. Such an approach aims to alleviate the computational and energy demands of edge devices while maintaining competitive model performance.

\begin{table*}[t]
\centering
\caption{Comparison of existing related approaches. Abbreviations: SNN, Spiking Neural Network; CNN, Convolutional Neural Network; FL, Federated Learning; LL, Local Learning; LWL, Layer-wise Learning; SG, Surrogate Gradient.}

\label{tab:related_work}

\small
\setlength{\tabcolsep}{4pt}
\renewcommand{\arraystretch}{0.9}

\resizebox{0.7\textwidth}{!}{%
\begin{tabular}{@{}lcccccc@{}}
\hline
\noalign{\vskip 2pt}
\multicolumn{1}{c}{Reference}
& \shortstack{SNN}
& \shortstack{CNN}
& \shortstack{FL}
& \shortstack{LL}
& \shortstack{LWL}
& \shortstack{SG}
\\
\hline

Skatchkovsky et al.~\cite{Skatchkovsky2020}
& \cmark & \xmark & \cmark & \cmark & \xmark & \xmark \\

Venkatesha et al.~\cite{Venkatesha2021}
& \cmark & \cmark & \cmark & \xmark & \xmark & \cmark \\

Yang et al.~\cite{Yang2022Lead}
& \cmark & \xmark & \cmark & \cmark & \xmark & \cmark \\

Xie et al.~\cite{Xie2022}
& \cmark & \cmark & \cmark & \xmark & \xmark & \cmark \\

Tumpa et al.~\cite{Tumpa2023}
& \cmark & \xmark & \cmark & \xmark & \xmark & \cmark \\

Karilanova et al.~\cite{Karilanova2026}
& \cmark & \xmark & \cmark & \xmark & \xmark & \cmark \\

Zanganeh et al.~\cite{Zanganeh2026}
& \cmark & \xmark & \cmark & \xmark & \xmark & \cmark \\

Kaimal et al.~\cite{Kaimal2026}
& \cmark & \cmark & \cmark & \xmark & \xmark & \cmark \\

Ororbia~\cite{Ororbia2023CSDP}
& \cmark & \xmark & \xmark & \cmark & \cmark & \xmark \\

Terres-Escudero et al.~\cite{TerresEscudero2024Robustness}
& \cmark & \xmark & \xmark & \cmark & \cmark & \cmark \\

Ghader et al.~\cite{Ghader2026BackpropagationFree}
& \cmark & \xmark & \xmark & \cmark & \cmark & \cmark \\

Xu et al.~\cite{FFGAF}
& \cmark & \cmark & \xmark & \cmark & \cmark & \xmark \\

\hline
\end{tabular}%
}

\end{table*}

\section {Proposed Method}\label{sec3}

In this section, we present a federated learning framework for spiking neural networks that employs layer-wise local learning. The approach combines a spiking convolutional architecture with a goodness-based local objective and standard FedAvg aggregation. The design eliminates the need for end-to-end backpropagation across layers during local training.

\subsection{Spiking Mechanism}
\label{subsec:architecture}
Let an input sample be represented as a dense spike-frame tensor \(x^{(0)} \in \mathbb{R}^{T \times C_{\text{in}} \times H \times W}\), where \(T\) denotes the number of timesteps, and \(C_{\text{in}}\) is the number of input channels. Also, $H$ and $W$ correspond to the spatial height and width obtained after converting the raw event stream into frames, respectively. The input sample $x^{(0)}$ is passed to the network which consists of \(L\) layers and each layer \(\ell = 1,\dots,L\) contains a spiking convolutional block:

\begin{figure}[t]
    \centering
    \includegraphics[width=0.8\textwidth]{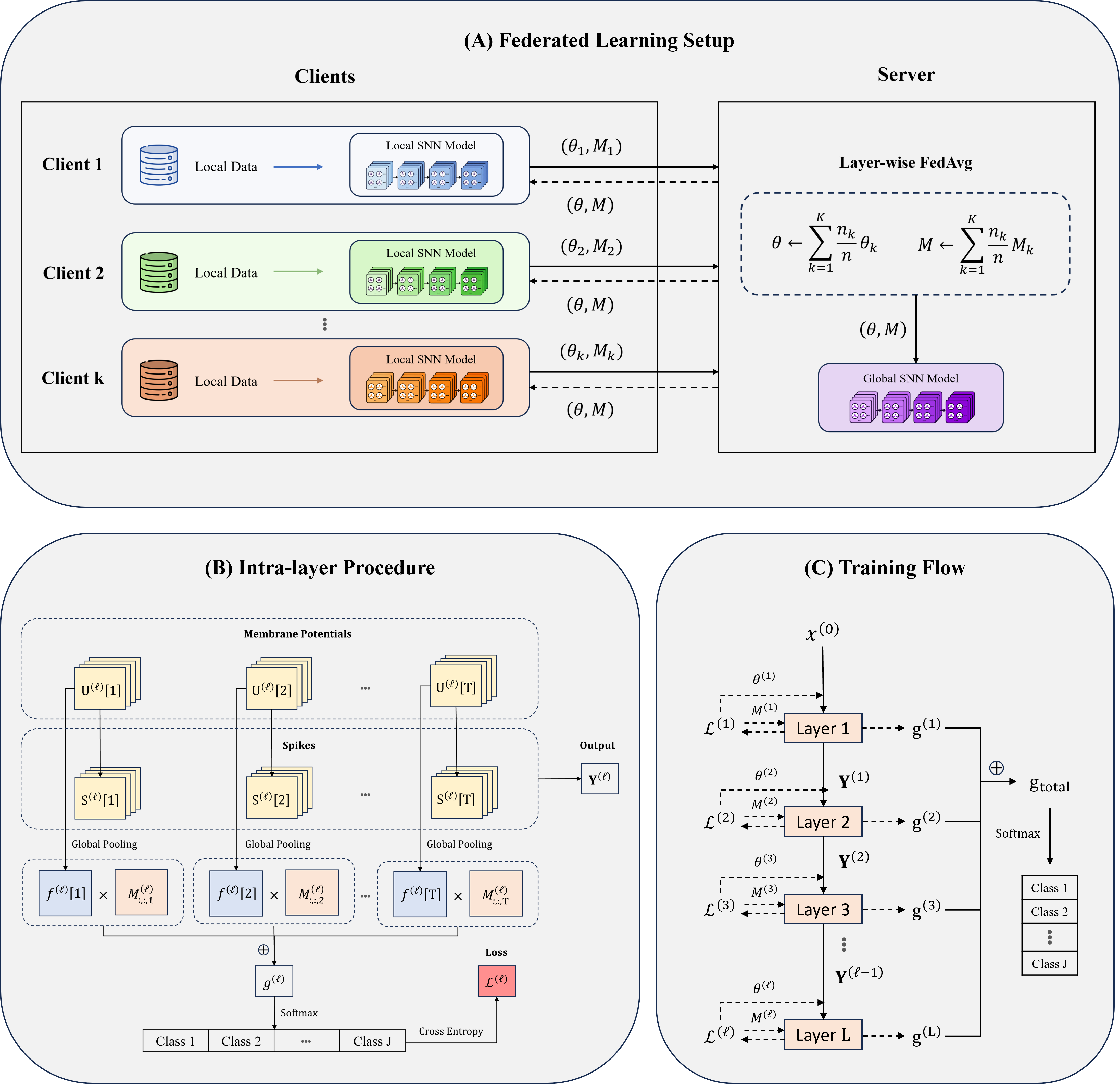}
    \caption{(A) Overview of the federated learning setup, (B) Training mechanism of each layer in the proposed layer-wise SNN training scheme, (C) Overall training flow between layers.}
    \label{fig:fl}
\end{figure}

\begin{equation}
U^{(\ell)}[t] = \beta^{(\ell)} U^{(\ell)}[t-1] + W^{(\ell)} * x^{(\ell-1)}[t] - S^{(\ell)}[t-1]\cdot U_{thr},
\label{eq:lif}
\end{equation}
where \(*\) denotes two-dimensional convolution, \(S^{(\ell-1)}[t]\) is the spike tensor arriving from the preceding layer at time \(t\), \(W^{(\ell)}\) is the convolutional weight tensor of the current stage, \(\beta^{(\ell)}\) is the membrane decay factor, and \(U_{thr}\) is the firing threshold. A spike is emitted whenever the membrane exceeds the threshold:
\begin{equation}
S^{(\ell)}[t] =
\begin{cases}
1, & \text{if } U^{(\ell)}[t] > U_{thr}, \\
0, & \text{otherwise}.
\end{cases}
\label{eq:spike}
\end{equation}
The non-differentiable Heaviside step in~\eqref{eq:spike} is replaced, during the local backward pass, by a smooth arctangent surrogate gradient of the form:
\begin{equation}
\frac{\partial S}{\partial U} \approx \frac{\psi}{2\bigl(1+(\tfrac{\pi}{2}\psi U)^2\bigr)}.
\label{eq:surrogate}
\end{equation}

\subsection{Layer-wise Local Learning via Goodness}
\label{subsec:local_learning}
Since layer-wise local learning is utilized, training is performed independently and sequentially across the layers of the network. At each layer $\ell$, the spatial statistics of the membrane potential are aggregated at every time step to obtain a compact feature representation. Specifically, the feature vector $f^{(\ell)}[t] \in \mathbb{R}^{C}$ combines the spatial mean and the spatial range of the membrane potential as follows:
\begin{equation}
f^{(\ell)}[t]=\gamma\cdot\operatorname{mean}_{H,W}\left(U^{(\ell)}[t]\right)+(1-\gamma)\cdot\left[\operatorname{max}_{H,W}\left(U^{(\ell)}[t]\right) -\operatorname{min}_{H,W}\left(U^{(\ell)}[t]\right)\right],
\label{eq:feature}
\end{equation}
where $\gamma$ controls the relative contributions of mean and range. The resulting temporal feature representation is subsequently combined with a learnable class-channel tensor $M^{(\ell)}\in\mathbb{R}^{C\times N\times T}$, where $N$ denotes the number of classes.
The tensor $M$ is obtained from a randomly initialized tensor $Q^{(\ell)}\in\mathbb{R}^{C\times N\times T}$ that is transformed using a temperature-scaled softmax over the class dimension:
\begin{equation}
M_{c,n,t}^{(\ell)} = \frac{\exp(Q_{c,n,t}^{(\ell)}/\tau)}{\sum_{n=1}^{N}\exp(Q_{c,n,t}^{(\ell)}/\tau)}.
\label{eq:weights}
\end{equation}

\begin{algorithm}[t]
\caption{Federated Layer-wise Local Learning for Spiking Neural Networks}
\label{alg:fosnn_fl}
\begin{algorithmic}[1]
\REQUIRE Number of clients $K$, communication rounds $R$, local epochs $E$, timesteps $T$, layers $L$, classes $N$, and model hyperparameters.
\ENSURE Global model parameters $\{\theta^{(\ell)},Q^{(\ell)}\}_{\ell=1}^{L}$.

\STATE Server initializes global parameters $\{\theta^{(\ell)},Q^{(\ell)}\}_{\ell=1}^{L}$.
\FOR{communication round $r=1,\ldots,R$}
    \STATE Server selects participating clients $\mathcal{S}_r$ and broadcasts global parameters.
    \FOR{each client $k\in\mathcal{S}_r$ \textbf{in parallel}}
        \STATE Initialize local parameters $\{\theta_k^{(\ell)},Q_k^{(\ell)}\}_{\ell=1}^{L}$.
        \FOR{local epoch $e=1,\ldots,E$}
            \STATE Initialize input $x^{(0)}[t]$ from local training data $(x,y)$.
            \FOR{layer $\ell=1,\ldots,L$}
                \FOR{$t=1,\ldots,T$}
                    \STATE Update membrane potential and generate spikes using Eqs.~(\ref{eq:lif})--(\ref{eq:spike}).
                \ENDFOR
                \STATE Extract spatial features from membrane potentials using Eq.~(\ref{eq:feature}).
                \STATE Compute the class-channel weights according to Eq.~(\ref{eq:weights}).
                \STATE Evaluate the layer-wise goodness scores using Eq.~(\ref{eq:goodness}).
                \STATE Compute the local classification loss according to Eq.~(\ref{eq:local_loss}).
                \STATE Independently update local layer parameters $\{\theta_k^{(\ell)},Q_k^{(\ell)}\}$.
                \STATE Pass the resulting spike train to the next layer.
            \ENDFOR
        \ENDFOR
        \STATE Client $k$ returns updated layer-wise parameters $\{\theta_k^{(\ell)},Q_k^{(\ell)}\}_{\ell=1}^{L}$.
    \ENDFOR
    \FOR{layer $\ell=1,\ldots,L$}
        \STATE Aggregate client parameters using sample-size-weighted FedAvg.
    \ENDFOR
    \STATE Broadcast aggregated global parameters to participating clients.
\ENDFOR
\end{algorithmic}
\end{algorithm}

This transformation normalizes the class-specific coefficients such that the total contribution of each channel across all classes is equal to one. The goodness vector $g\in\mathbb{R}^{N}$ is obtained by temporal accumulation:
\begin{equation}
g^{(\ell)} = \sum_{t=1}^{T} f^{(\ell)}[t]\,M_{:,:,t}^{(\ell)}.
\label{eq:goodness}
\end{equation}
In contrast to backpropagation-based approaches, in which the final decision is typically made at the last layer, the proposed learning process is designed such that each layer independently produces a decision output. Consequently, the final prediction is not necessarily determined exclusively by the last layer. 
Furthermore, the parameters of each layer are optimized using only the local information available at that layer. Specifically, each layer is equipped with its own dedicated optimizer and is updated by minimizing a local classification loss on its goodness. The loss of layer $\ell$ is calculated as follows:
\begin{equation}
\mathcal{L}^{(\ell)} = \operatorname{CE}\bigl(Softmax(g^{(\ell)}), y\bigr).
\label{eq:local_loss}
\end{equation}
After local training of each layer over $T$ timesteps, the resulting spike tensor is collected to construct the layer's output representation, defined as follows:
\begin{equation}
\begin{aligned}
\mathbf{Y}^{(\ell)}
&= \left\{ \mathbf{S}^{(\ell)}(t) \right\}_{t=1}^{T}.
\end{aligned}
\end{equation}

As illustrated in Fig.~\ref{fig:fl}(B), the proposed layer-wise learning method generates a classification output at each layer, in contrast to conventional backpropagation-based neural networks, which typically produce a single classification output at the end of the network. Therefore, the goodness values of all layers are aggregated to obtain the final prediction, as follows:
\begin{equation}
\begin{aligned}
g_{total}=\sum_{\ell=1}^{L} g^{(\ell)},
\end{aligned}
\end{equation}
where \(L\) denotes the total number of layers and \({g}^{(\ell)}\) represents the vector of goodness scores produced by the \(\ell\)-th layer. After the goodness values computed at different layers are summed, the resulting aggregate scores are passed through the softmax function to obtain the final classification output of the network. Because the loss of layer \(\ell\) depends only on the activations produced by that layer, the gradients never flow through the boundaries of the layer and do not require propagation of the gradient throughout the network. Consequently, the algorithm is free of the weight-transport and update-locking problems of backpropagation through time. After local loss calculation in each layer, the convolutional parameters and elements of the learnable matrix Q are updated.

In each communication round of federated learning, after a prescribed number of local training epochs, each client returns its updated layer-specific parameters, denoted by \(\{\theta_k^{(\ell)}, M_k^{(\ell)}\}_{k=1}^{K}\). The server then performs sample-size-weighted FedAvg independently for each layer, according to:

\begin{equation}
\theta^{(\ell)}
\leftarrow
\sum_{k=1}^{K}\frac{n_k}{n}\,\theta_k^{(\ell)},
\qquad
M^{(\ell)}
\leftarrow
\sum_{k=1}^{K}\frac{n_k}{n}\,M_k^{(\ell)},
\end{equation}

where \(K\) denotes the number of participating clients, \(n_k\) is the number of training samples available at client \(k\), and $n = \sum_{k=1}^{K} n_k$ represents the total number of training samples across all clients. The aggregated layer-wise parameters are subsequently redistributed to the clients to initialize the next communication round, thereby continuing the federated training process. The complete procedure is summarized in Algorithm~\ref{alg:fosnn_fl}.

\section{Experiments}
\label{sec4}

To evaluate the effectiveness of the proposed approach, we conducted a series of experiments. The first part of this section outlines our study's datasets and implementation details, and the second part reports the performance outcomes, compares with baseline approaches, and discusses key findings and insights derived from the results.

\subsection{Experimental Setup}
We evaluate the proposed federated layer-wise SNN on two neuromorphic benchmarks: DVS-Gesture and SHD. 
The DVS128 Gesture dataset~\cite{DVS} is a widely used benchmark for visual gesture recognition, comprising 11 hand-gesture classes captured using a DVS128 camera. Each sample is represented at a spatial resolution of \(128\times128\) pixels.
The Spiking Heidelberg Digits (SHD) dataset~\cite{SHD} is a neuromorphic audio classification benchmark comprising 20 spoken-digit classes with 700 cochlear channels.

We consider a cross-silo federated setting with \(K\in\{3,15\}\) total clients, and one-third of the total number of clients participate in each communication round. Training proceeds for 20 and 100 communication rounds for SHD and DVS-Gesture, respectively. The number of local epochs performed by each client for SHD and DVS-Gesture are 10 and 2, respectively. Data distributions across clients are commonly classified as IID and Non-IID~\cite{Gutierrez2024NonIIDDI}. In the IID setting, clients' local datasets are independently sampled from the same probability distribution, resulting in relatively homogeneous data. In contrast, the Non-IID setting involves heterogeneous data distributions across clients, reflecting differences in local data characteristics and class distributions~\cite{Dsing2025Leveraging}. In Non-IID configurations, the degree of data heterogeneity can be controlled using the concentration parameter $\alpha$ of the Dirichlet distribution, where smaller values of~$\alpha$ produce greater data imbalance across clients, while larger values result in more homogeneous data distributions~\cite{Li2021FederatedLO}.

The global model comprises a four-layer convolutional spiking neural network, with each layer consisting of a spiking convolutional block followed by a LIF neuron. The channel dimensions progress to \(100\), \(200\), and \(400\), with the final layer maintaining~\(400\) channels. All convolutional layers employ \(3\times3\) kernels with padding~\(1\), while \(2\times2\) average pooling precedes the second, third, and fourth layers.

To progressively increase the degree of temporal integration with network depth, a depth-dependent decay coefficient is adopted. Specifically, the decay coefficient increases linearly from $\beta_{\min}$ in the shallowest layer to $\beta_{\max}$ in the deepest layer. Consequently, for a network comprising $L$ layers, the decay coefficient at layer $\ell$ is defined as
\begin{equation}
\beta^{(\ell)} = \beta_{\min} + \left(\beta_{\max}-\beta_{\min}\right)\frac{\ell -1}{L-1}.
\label{eq:beta_schedule}
\end{equation}
This formulation results in relatively faster temporal leakage in the early layers and progressively stronger temporal integration in deeper layers, thereby allowing the network to capture temporal dependencies at different timestep across its depth. The firing threshold is fixed at \(U_{\mathrm{thr}}=1.0\) and the surrogate gradient is the arctangent function~\cite{arctangent} with \(\alpha=2\).

Every layer is equipped with its own AdamW optimizer~\cite{Adam} with a learning rate of \(0.002\) and a weight decay \(5\times 10^{-4}\). The learning rate follows a cosine decay schedule from \(0.002\) down to \(10^{-4}\) over the determined communication rounds. Batch size is set to 16 and 64 for DVS-Gesture and SHD, respectively.

\subsection{Experimental Results and Analysis}
To evaluate the effectiveness of the proposed layer-wise local learning approach in federated spiking neural networks, we compare its classification performance with that of Karilanova et al.~\cite{Karilanova2026} on the SHD and DVS-Gesture datasets, as reported in Table~\ref{tab:combined_comparison}. The evaluation is conducted under two distinct client configurations, denoted as Scenarios A and B. In Scenario A, the federated learning setting consists of three clients, with one client selected to participate in each communication round. In Scenario B, there are 15 clients, of which five are selected to participate in each communication round. The comparison considers three aggregation strategies for the baseline method, namely FedAvg, FedTA-Int, and FedTA-Eul, whereas the proposed method is evaluated using FedAvg. The results demonstrate that the proposed layer-wise local learning approach consistently achieves higher classification accuracy across both datasets and client configurations.

On the SHD dataset, the proposed method achieves accuracies of $82.33\%$ and $73.85\%$ under Scenarios A and B, respectively. Under Scenario A, the proposed method outperforms the FedAvg baseline of Karilanova et al., which achieves $79.20\%$. The performance gap becomes more pronounced under Scenario B. The proposed method achieves an accuracy of $73.85\%$, compared with $67.50\%$ for FedAvg, $55.60\%$ for FedTA-Int, and $54.70\%$ for FedTA-Eul. This substantial improvement under Scenario B indicates that the proposed approach maintains stronger classification performance in a more distributed client configuration.

\begin{table*}[t]
\centering
\caption{Comparison of methods on the SHD and DVS-Gesture datasets across different client configurations under IID data distribution.}
\label{tab:combined_comparison}

\footnotesize
\setlength{\tabcolsep}{5pt}

\begin{subtable}[t]{\textwidth}
\centering
\caption{SHD Dataset}
\label{tab:shd_sub}

\resizebox{0.7\linewidth}{!}{%
\begin{tabular}{cccc}
\toprule
Configuration & Method & Aggregation & Accuracy (\%) \\
\midrule
\multirow{4}{*}{Scenario A}
& \multirow{3}{*}{Karilanova et al.~\cite{Karilanova2026}} & FedAvg & 79.20 \\
& & FedTA-Int & 78.90 \\
& & FedTA-Eul & 78.90 \\
\cmidrule(l){2-4}
& Proposed Method & FedAvg & \textbf{82.33} \\
\midrule
\multirow{4}{*}{Scenario B}
& \multirow{3}{*}{Karilanova et al.~\cite{Karilanova2026}} & FedAvg & 67.50 \\
& & FedTA-Int & 55.60 \\
& & FedTA-Eul & 54.70 \\
\cmidrule(l){2-4}
& Proposed Method & FedAvg & \textbf{73.85} \\
\bottomrule
\end{tabular}%
}
\end{subtable}

\vspace{1em}

\begin{subtable}[t]{\textwidth}
\centering
\caption{DVS-Gesture Dataset}
\label{tab:dvs_sub}

\resizebox{0.7\linewidth}{!}{%
\begin{tabular}{cccc}
\toprule
Configuration & Method & Aggregation & Accuracy (\%) \\
\midrule
\multirow{4}{*}{Scenario A}
& \multirow{3}{*}{Karilanova et al.~\cite{Karilanova2026}} & FedAvg & 83.40 \\
& & FedTA-Int & 82.10 \\
& & FedTA-Eul & 82.40 \\
\cmidrule(l){2-4}
& Proposed Method & FedAvg & \textbf{85.42} \\
\midrule
\multirow{4}{*}{Scenario B}
& \multirow{3}{*}{Karilanova et al.~\cite{Karilanova2026}} & FedAvg & 80.30 \\
& & FedTA-Int & 78.20 \\
& & FedTA-Eul & 76.30 \\
\cmidrule(l){2-4}
& Proposed Method & FedAvg & \textbf{81.25} \\
\bottomrule
\end{tabular}%
}
\end{subtable}

\end{table*}

A similar trend is observed on the DVS-Gesture dataset. In Scenario A, the proposed method achieves an accuracy of $85.42\%$, exceeding the $83.40\%$ obtained by the FedAvg baseline by approximately $2\%$. Under Scenario B, the proposed method reaches an accuracy of $81.25\%$, compared with $80.30\%$ for FedAvg. Although the performance advantage is smaller under Scenario B than under Scenario A when compared with the FedAvg baseline, the proposed method remains the best-performing approach among the evaluated methods. These findings support the effectiveness of the proposed layer-wise local learning approach in the evaluated federated SNN settings. By enabling local optimization at individual network layers without requiring end-to-end backpropagation through the entire network, the proposed approach offers a promising alternative to the evaluated baseline configuration.

\begin{table*}[t]
	\centering
	\caption{Performance and computational cost under different client configurations and data distributions for the SHD and DVS-Gesture datasets. The concentration parameter is set to 0.5 for the Non-IID configuration. MACs and energy are calculated for a sample processing in a single client's local epoch.}
	\label{tab:performance_comparison}
	
	\begin{subtable}{\textwidth}
		\centering
		\caption{SHD dataset}
		\label{tab:shd_results}
		
		\resizebox{\linewidth}{!}{%
			\begin{tabular}{@{}ccccccc@{}}
				\toprule
				Configuration & Method & Distribution &
				Accuracy (\%) & Parameters (M) & MACs (G) & Energy (J) \\
				\midrule
				
				\multirow[c]{4}{*}[-1.5ex]{Scenario A}
				& \multirow[c]{2}{*}{Backpropagation}
				& IID & 76.68 & \multirow[c]{2}{*}{2.35}
				& \multirow[c]{2}{*}{2.86} & \multirow[c]{2}{*}{0.009} \\
				
				\cmidrule(lr){3-4}
				& & Non-IID & 62.81 & & & \\
				
				\cmidrule(lr){2-7}
				& \multirow[c]{2}{*}{Proposed Method}
				& IID & 82.33 & \multirow[c]{2}{*}{2.56}
				& \multirow[c]{2}{*}{1.91} & \multirow[c]{2}{*}{0.006} \\
				
				\cmidrule(lr){3-4}
				& & Non-IID & 70.63 & & & \\
				
				\midrule
				
				\multirow[c]{4}{*}[-1.5ex]{Scenario B}
				& \multirow[c]{2}{*}{Backpropagation}
				& IID & 59.54 & \multirow[c]{2}{*}{2.35}
				& \multirow[c]{2}{*}{2.86} & \multirow[c]{2}{*}{0.009} \\
				
				\cmidrule(lr){3-4}
				& & Non-IID & 49.60 & & & \\
				
				\cmidrule(lr){2-7}
				& \multirow[c]{2}{*}{Proposed Method}
				& IID & 73.85 & \multirow[c]{2}{*}{2.56}
				& \multirow[c]{2}{*}{1.91} & \multirow[c]{2}{*}{0.006} \\
				
				\cmidrule(lr){3-4}
				& & Non-IID & 69.30 & & & \\
				
				\bottomrule
			\end{tabular}%
		}
	\end{subtable}
	
	\vspace{0.8em}
	
	
    \begin{subtable}{\textwidth}
        \centering
        \caption{DVS-Gesture dataset}
        \label{tab:dvs_gesture_results}
    
        \resizebox{\linewidth}{!}{%
            \begin{tabular}{@{}ccccccc@{}}
                \toprule
                Configuration & Method & Distribution &
                Accuracy (\%) & Parameters (M) & MACs (G) & Energy (J) \\
                \midrule
    
                \multirow[c]{4}{*}[-1.5ex]{Scenario A}
                & \multirow[c]{2}{*}{Backpropagation}
                & IID & 83.33 & \multirow[c]{2}{*}{2.35}
                & \multirow[c]{2}{*}{3.13} & \multirow[c]{2}{*}{0.010} \\
    
                \cmidrule(lr){3-4}
                & & Non-IID & 78.12 & & & \\
    
                \cmidrule(lr){2-7}
                & \multirow[c]{2}{*}{Proposed Method}
                & IID & 85.42 & \multirow[c]{2}{*}{2.44}
                & \multirow[c]{2}{*}{2.11} & \multirow[c]{2}{*}{0.007} \\
    
                \cmidrule(lr){3-4}
                & & Non-IID & 78.47 & & & \\
    
                \midrule
    
                \multirow[c]{4}{*}[-1.5ex]{Scenario B}
                & \multirow[c]{2}{*}{Backpropagation}
                & IID & 71.18 & \multirow[c]{2}{*}{2.35}
                & \multirow[c]{2}{*}{3.13} & \multirow[c]{2}{*}{0.010} \\
    
                \cmidrule(lr){3-4}
                & & Non-IID & 66.32 & & & \\
    
                \cmidrule(lr){2-7}
                & \multirow[c]{2}{*}{Proposed Method}
                & IID & 81.25 & \multirow[c]{2}{*}{2.44}
                & \multirow[c]{2}{*}{2.11} & \multirow[c]{2}{*}{0.007} \\
    
                \cmidrule(lr){3-4}
                & & Non-IID & 73.26 & & & \\
    
                \bottomrule
            \end{tabular}%
        }
    \end{subtable}

\end{table*}

Table~\ref{tab:performance_comparison} presents a comprehensive comparison between the proposed method and the conventional backpropagation-based approach, which has the architecture most similar to our architecture. The purpose of providing this table was to ensure a fair comparison between the proposed method and the backpropagation-based approach in terms of performance metrics, computational cost, and energy consumption. Furthermore, the performance differences between the methods under homogeneous and heterogeneous data distributions have also been investigated. With these considerations, the evaluation considers two experimental configurations, Scenario A and Scenario B, under both independent and identically distributed and non-independent and identically distributed data distributions. In the Non-IID setting, the Dirichlet concentration coefficient is fixed at 0.5 to introduce statistical heterogeneity among the participating clients.

To estimate the computational energy consumption of the evaluated networks, we adopt an operation-based energy model derived from a 45-nm CMOS technology process, following the methodology presented in~\cite{CMOS}. Specifically, the energy costs of a multiplication and an addition are assumed to be 3.1 pJ and 0.1 pJ, respectively. Accordingly, the energy consumption of a single MAC operation is estimated as 3.2~pJ. We calculate the total number of MAC operations required for a single forward pass through the network and estimate its corresponding energy consumption. Since the backward pass in backpropagation-based training incurs approximately twice the computational cost of the forward pass~\cite{backwardbp}, the total energy consumption per training step is approximated as three times the forward-pass energy. In contrast, in the proposed method, the backward-pass computational cost is equal to the forward-pass due to the layer-wise local learning mechanism. Consequently, the total energy consumption of training the model is approximated as twice the forward-pass energy.

For the SHD dataset, the proposed method consistently achieves higher classification accuracy than conventional backpropagation under both experimental configurations and data distributions. In Scenario A, the proposed approach obtains an accuracy of 82.33\% under IID conditions, outperforming backpropagation by 5.65\%. Under Non-IID conditions, its accuracy reaches 70.63\%, representing an improvement of 7.82\% over the conventional approach. The performance advantage becomes even more pronounced in Scenario B. Specifically, the proposed method achieves 73.85\% accuracy under IID conditions, compared with 59.54\% for backpropagation. Similarly, under Non-IID conditions, the proposed approach achieves 69.30\%, exceeding the baseline performance of 49.60\%. These findings indicate that the proposed method provides substantially improved robustness to variations in client configurations, particularly under the more challenging conditions represented by Scenario B.

Regarding computational complexity, the proposed method requires 2.56 million parameters, compared with 2.35 million parameters for conventional backpropagation. This represents a modest increase in model size due to the values in the proposed learnable tensor, as described in Eq.~\ref{eq:weights}. Nevertheless, this additional parameter overhead is accompanied by a considerable reduction in computational operations. Specifically, the proposed approach reduces the number of MACs per sample by approximately 33\%. This computational advantage is also reflected in energy consumption, which represents an improvement of approximately 33\%. These computational characteristics remain unchanged across the two experimental configurations and data distributions because the reported values for MACs and energy consumption are calculated per data sample.

\begin{figure*}[t]
    \centering

    \begin{subfigure}[t]{0.75\textwidth}
        \centering
        \includegraphics[width=\linewidth]{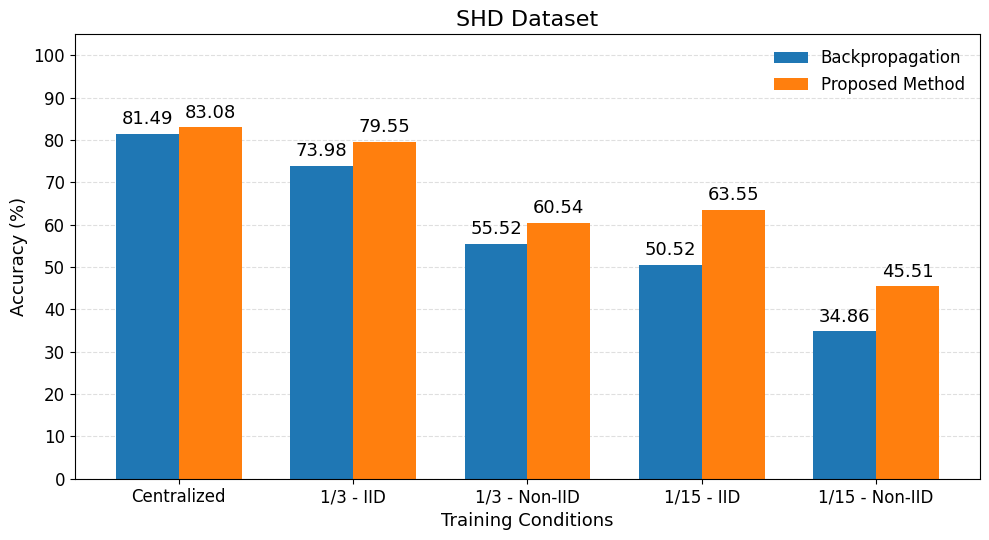}
        \caption{SHD dataset.}
        \label{fig:nofl_shd}
    \end{subfigure}

    \vspace{0.5em}

    \begin{subfigure}[t]{0.75\textwidth}
        \centering
        \includegraphics[width=\linewidth]{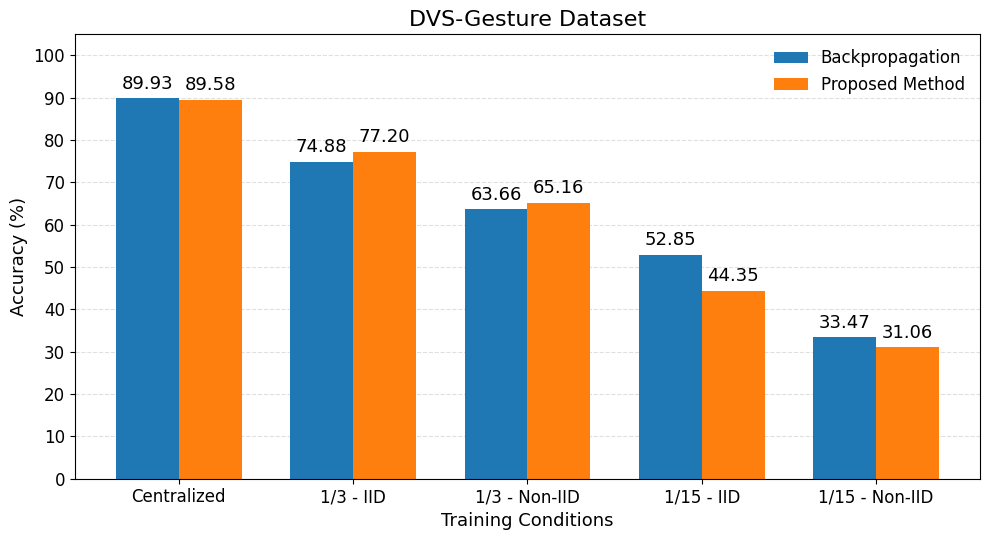}
        \caption{DVS-Gesture dataset.}
        \label{fig:nofl_dvs}
    \end{subfigure}

    \caption{Accuracy comparison between Backpropagation and the proposed method under different non-federated learning training conditions. (Centralized denotes the setting where the entire dataset is available at a single location. The $1/n$ represent local-only training without FL, where each client has access to $1/n$ of the total dataset)}

    \label{fig:nofl}

\end{figure*}

A similar performance trend is observed on the DVS-Gesture dataset. Under Scenario A, the proposed method achieves an accuracy of 85.42\% under IID conditions, improving upon the backpropagation baseline of 83.33\% by roughly 2\%. Under Non-IID conditions, the proposed approach achieves 78.47\%, compared with 78.12\% for backpropagation. In Scenario B, the performance difference becomes more significant. The proposed method achieves 81.25\% accuracy under IID conditions, whereas conventional backpropagation obtains only 71.18\%, corresponding to an improvement of approximately 10\%. Under Non-IID conditions, the proposed method reaches 73.26\%, outperforming the baseline of 66.32\%.

In terms of computational efficiency on DVS-Gesture, the proposed architecture contains 2.44 million parameters, representing an increase relative to the 2.35 million parameters of the backpropagation-based model. Despite this modest increase in parameter count, the proposed method substantially reduces computational complexity. The number of MACs decreases from 3.13 to 2.11 billion, corresponding to a reduction of approximately 33\%. Furthermore, energy consumption decreases from 0.010 J to 0.007 J. These results demonstrate that the proposed approach achieves a favorable trade-off between model capacity and computational efficiency, enabling improved classification performance with substantially lower computational and energy requirements.

Fig.~\ref{fig:nofl} illustrates a comparative evaluation of the proposed method and conventional backpropagation across non-FL conditions. The experiments consider five distinct configurations, including centralized training, local-only training with one-third and one-fifteenth of the total dataset under IID and Non-IID distributions. Unlike federated learning, the local-only configurations do not involve parameter aggregation or communication among clients. Instead, each client independently trains its model using only its locally available data. This experimental design enables an investigation of the learning capabilities of both approaches under progressively restricted data availability and varying degrees of statistical heterogeneity.

For the SHD dataset, the centralized configuration demonstrates that the proposed method achieves an accuracy of 83.08\%, outperforming conventional backpropagation, which obtains 81.49\%. This indicates that the proposed learning strategy can achieve better classification performance when the entire training dataset is available at a single location. Under the one-third IID configuration, the proposed method achieves 79.55\%, whereas conventional backpropagation obtains 73.98\%. When the local data distribution becomes Non-IID, the proposed method achieves 60.54\%, exceeding the backpropagation baseline of 55.52\% by approximately 5\%. 

A more pronounced difference emerges when the available local training data are further reduced to one-fifteenth of the entire dataset. Under the IID configuration, the proposed method achieves an accuracy of 63.55\%, substantially outperforming conventional backpropagation, which reaches only 50.52\%. This represents an improvement of roughly 13\%. A similar advantage is observed under the Non-IID configuration, where the proposed method obtains 45.51\% accuracy compared with 34.86\% for backpropagation. These results highlight the potential of the proposed learning strategy to preserve classification performance under severe data scarcity. In particular, its substantial advantage in the one-fifteenth configurations suggests that it can extract more discriminative information from restricted local training data than conventional backpropagation.

\begin{figure*}[t]
\centering

\begin{subfigure}[t]{0.75\textwidth}
    \centering
    \includegraphics[width=\linewidth]{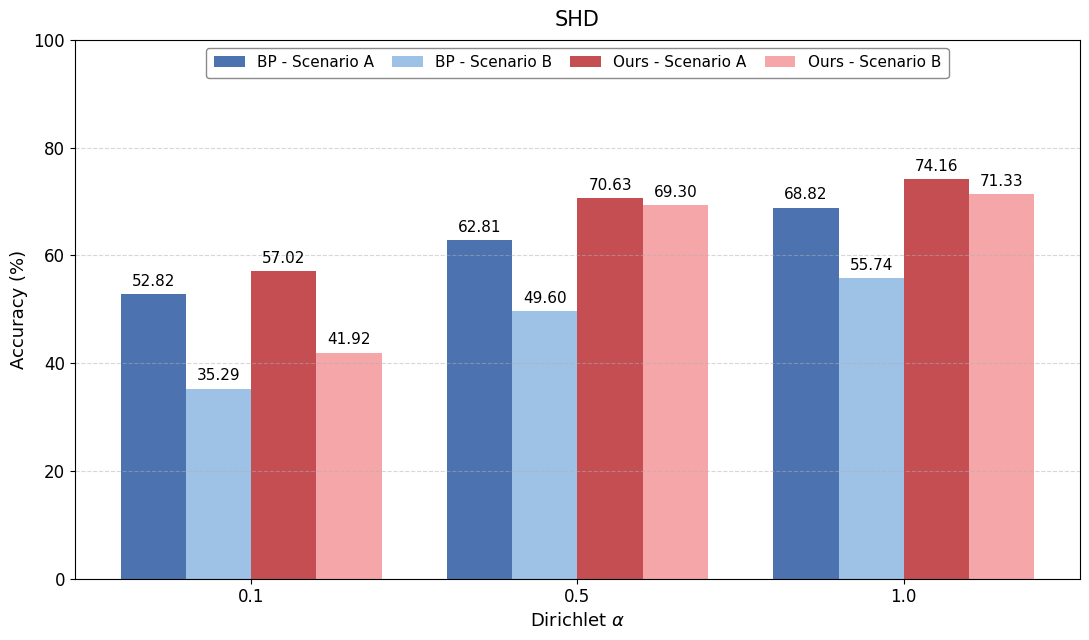}
    \caption{SHD dataset.}
    \label{fig:accuracy_shd}
\end{subfigure}

\vspace{0.5em}

\begin{subfigure}[t]{0.75\textwidth}
    \centering
    \includegraphics[width=\linewidth]{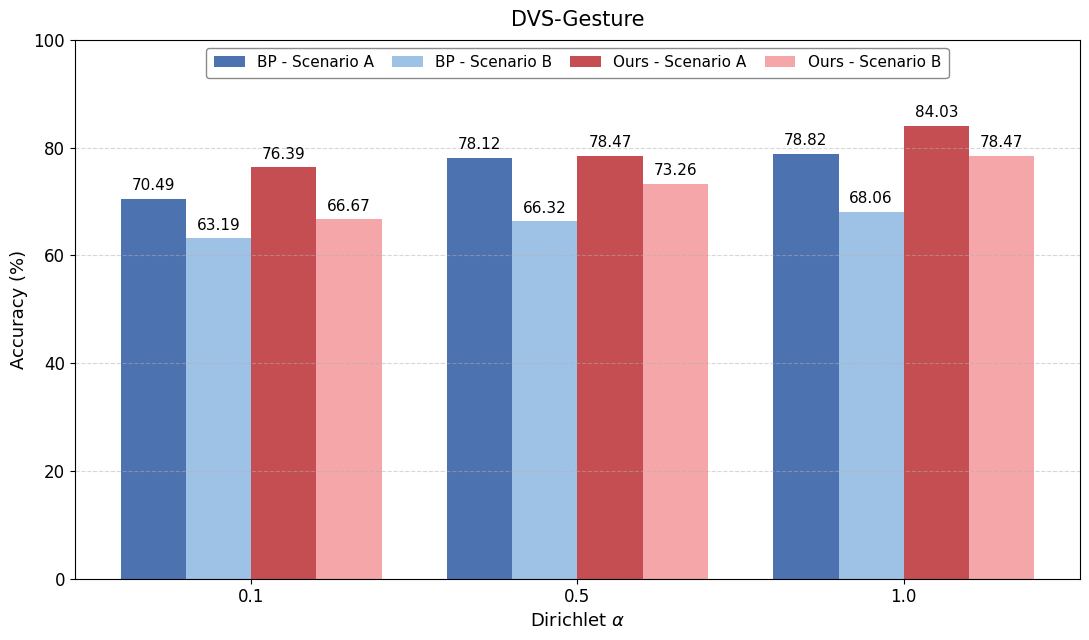}
    \caption{DVS-Gesture dataset.}
    \label{fig:accuracy_dvs}
\end{subfigure}

\caption{Comparison of test accuracy achieved by BP and the proposed method under different Dirichlet concentration parameters ($\alpha$) and client participation scenarios. Scenario A corresponds to 1 participating client out of 3, while Scenario B corresponds to 5 participating clients out of 15.}
\label{fig:alpha}

\end{figure*}

The DVS-Gesture results exhibit complementary characteristics. In the centralized configuration, the proposed method achieves 89.58\% accuracy, slightly below the 89.93\% obtained by conventional backpropagation. It demonstrates that the proposed approach remains competitive when trained using the complete dataset. Under the one-third IID configuration, the proposed method achieves 77.20\%, outperforming conventional backpropagation, which obtains 74.88\%. A similar advantage is observed under the one-third Non-IID configuration, where the proposed method reaches 65.16\%, compared with 63.66\% for backpropagation.

However, when the amount of locally available training data is reduced to one-fifteenth of the complete dataset, conventional backpropagation demonstrates a performance advantage. Under IID conditions, it achieves 52.85\% accuracy, compared with 44.35\% for the proposed method. Under Non-IID conditions, backpropagation obtains 33.47\%, exceeding the proposed method's performance of 31.06\%. Although the proposed approach remains competitive, these results show that its relative advantage is less consistent on DVS-Gesture than on the SHD dataset when data scarcity becomes severe because complexity of input data is higher in DVS-Gesture and it has fewer training samples than the SHD dataset.

Fig.~\ref{fig:alpha} presents a comprehensive comparison of the test accuracy achieved by the BP baseline and the proposed method under different levels of data heterogeneity and client participation scenarios. The experiments consider three Dirichlet concentration parameters, namely $\alpha=0.1$, $\alpha=0.5$, and $\alpha=1.0$, where smaller values indicate a higher degree of statistical heterogeneity among clients. Two participation scenarios are investigated. Scenario A involves one participating client out of three total clients, whereas Scenario B involves five participating clients out of fifteen total clients.

For the SHD dataset, the proposed method consistently outperforms the BP baseline across all Dirichlet concentration parameters and both participation scenarios. Under Scenario A, the proposed method achieves accuracies of 57.02\%, 70.63\%, and 74.16\% for $\alpha=0.1$, $\alpha=0.5$, and $\alpha=1.0$, respectively, compared with 52.82\%, 62.81\%, and 68.82\% obtained by BP. A more substantial performance improvement is observed under Scenario B, where the proposed method achieves 41.92\%, 69.30\%, and 71.33\%, compared with 35.29\%, 49.60\%, and 55.74\% obtained by BP.

Similar trends are observed on the DVS-Gesture dataset. Under Scenario A, the proposed method achieves 76.39\%, 78.47\%, and 84.03\% accuracy across the three Dirichlet concentration parameters, consistently outperforming BP, which obtains 70.49\%, 78.12\%, and 78.82\%. Under Scenario B, the proposed method also consistently achieves higher accuracy than BP, obtaining 66.67\%, 73.26\%, and 78.47\%, compared with 63.19\%, 66.32\%, and 68.06\% for the baseline. Notably, the proposed method achieves its highest accuracy of 84.03\% on this dataset under Scenario A with $\alpha=1.0$.

\section{Conclusion} 
\label{sec5} 

This work investigated a layer-wise local learning approach for spiking neural networks in a federated learning setting, with the aim of improving classification performance while reducing computational cost and energy consumption. The proposed method provides an alternative to conventional backpropagation-based training by enabling local learning at individual layers, thereby offering a promising approach to the development of computationally efficient and privacy-preserving distributed SNNs. Its performance was evaluated on the SHD and DVS-Gesture datasets under different client configurations and both IID and Non-IID data distributions. The experimental results demonstrate that the proposed method achieves consistent accuracy improvements on the SHD dataset across all evaluated configurations and data distributions. On the DVS-Gesture dataset, it also improves accuracy in most evaluated settings, but there are some challenges associated with heterogeneous local data when only a very limited amount of data is available. These findings suggest that the proposed layer-wise learning strategy can improve classification performance in federated SNNs, while its effectiveness may depend on the dataset and the degree of data heterogeneity across clients. Beyond its classification performance, the proposed method achieves an approximately 33\% reduction in computational complexity and energy consumption compared with similar BP-based approaches. This improvement is primarily attributed to its layer-wise learning mechanism, which eliminates the need for global error backpropagation. These results indicate that the proposed method offers a favorable trade-off between classification performance and computational efficiency, which is particularly relevant to resource-constrained neuromorphic and edge computing environments. Despite these promising results, further investigations can be conducted to reduce the computational cost of the proposed model. One potential direction is to reduce the number of total learnable tensors, which are currently maintained independently for each layer. Regarding privacy preservation and defense against attacks, the proposed model may also offer greater resilience to attacks such as gradient inversion compared to backpropagation-based methods. This potential advantage stems from the fact that gradients are computed locally at each layer and are not interconnected across different layers. Further investigation through various experiments and more comprehensive analyzes could provide valuable insights into this aspect.

\backmatter

\begingroup
\interlinepenalty=10000
\bibliography{sn-bibliography}
\endgroup

\end{document}